\documentclass[10pt,twocolumn,letterpaper]{article}
\usepackage[pagenumbers]{cvpr}
\usepackage{colortbl}
\usepackage{multirow}
\usepackage{hhline}

\usepackage{microtype}

\definecolor{cvprblue}{rgb}{0.21,0.49,0.74}
\usepackage[pagebackref,breaklinks,colorlinks,allcolors=cvprblue]{hyperref}
\def\confName{CVPR}
\def\confYear{2027}

\makeatletter
\patchcmd{\@maketitle}{\vskip .375in}{\vskip .20in}{}{}
\patchcmd{\@maketitle}{\vspace*{24pt}}{\vspace*{12pt}}{}{}
\patchcmd{\@maketitle}{\vspace*{12pt}}{\vspace*{6pt}}{}{}
\makeatother

\title{TRACE-J: Task-State Revision with Action-Conditioned Experience for Vision-and-Language Navigation}
\author{%
Haodong Lu$^{1,*}$\quad
Zejian Kang$^{2,*}$\quad
Zekai Chen$^{1}$\quad
Xunkai Li$^{1}$\quad
Xiangru Huang$^{2,\dagger}$\\[3pt]
{\normalsize $^{1}$Beijing Institute of Technology \qquad $^{2}$Westlake University}\\[1pt]
{\footnotesize $^{*}$Equal contribution \qquad $^{\dagger}$Corresponding author}%
}
\begin{document}
\maketitle
\begin{abstract}
Vision-and-language navigation (VLN) requires agents to follow language instructions in unknown environments using partial visual observations. Recent VLM-based VLN approaches typically annotate candidate waypoints on the observed images and provide these annotated images along with the language instructions to VLMs for waypoint selection. However, this process faces three coupled challenges:
\textbf{(1) Unreliable and costly readout.}
Candidate ordering can influence action selection, unconstrained generation may produce invalid outputs, and token-by-token reasoning introduces latency.
\textbf{(2) Persistent state errors.}
Once accepted into task memory, incorrect judgments can propagate to dependent task states and misguide subsequent navigation.
\textbf{(3) Costly verification.}
Re-examining all subtasks incurs substantial overhead, making selective verification necessary to identify and correct erroneous task states. To address these challenges, we propose \textbf{TRACE-J}, a framework for \underline{T}ask-state \underline{R}evision with \underline{A}ction-\underline{C}onditioned \underline{E}xperience. To improve \textbf{decision reliability and efficiency}, Order-Calibrated Jev-like Decisions (OC-Jev) performs first-token scoring with order-calibrated aggregation to mitigate candidate-order bias and reduce latency. To address \textbf{persistent state errors}, Revisable Experience Graph (REG) links subtask states to their supporting evidence and predecessor dependencies, enabling revision of affected task states. To resolve \textbf{costly verification}, Selective Completion Verification (SCV) schedules targeted audits and confirms contradictory evidence before triggering retraction. Evaluated on the full R2R-CE and English RxR-CE \texttt{val-unseen} splits, TRACE-J achieves \textbf{54.2\%} SR on R2R-CE (\textbf{5.3} points above the strongest full-split baseline and \textbf{4.9} points above the highest reported subset baseline) and \textbf{44.79\%} SR (\textbf{56.60} nDTW) on RxR-CE, with mean waypoint decision times of \textbf{0.43\,s} and \textbf{0.45\,s}.
\end{abstract}

\section{Introduction}

\begin{figure}[t]
\centering
\includegraphics[width=\columnwidth]{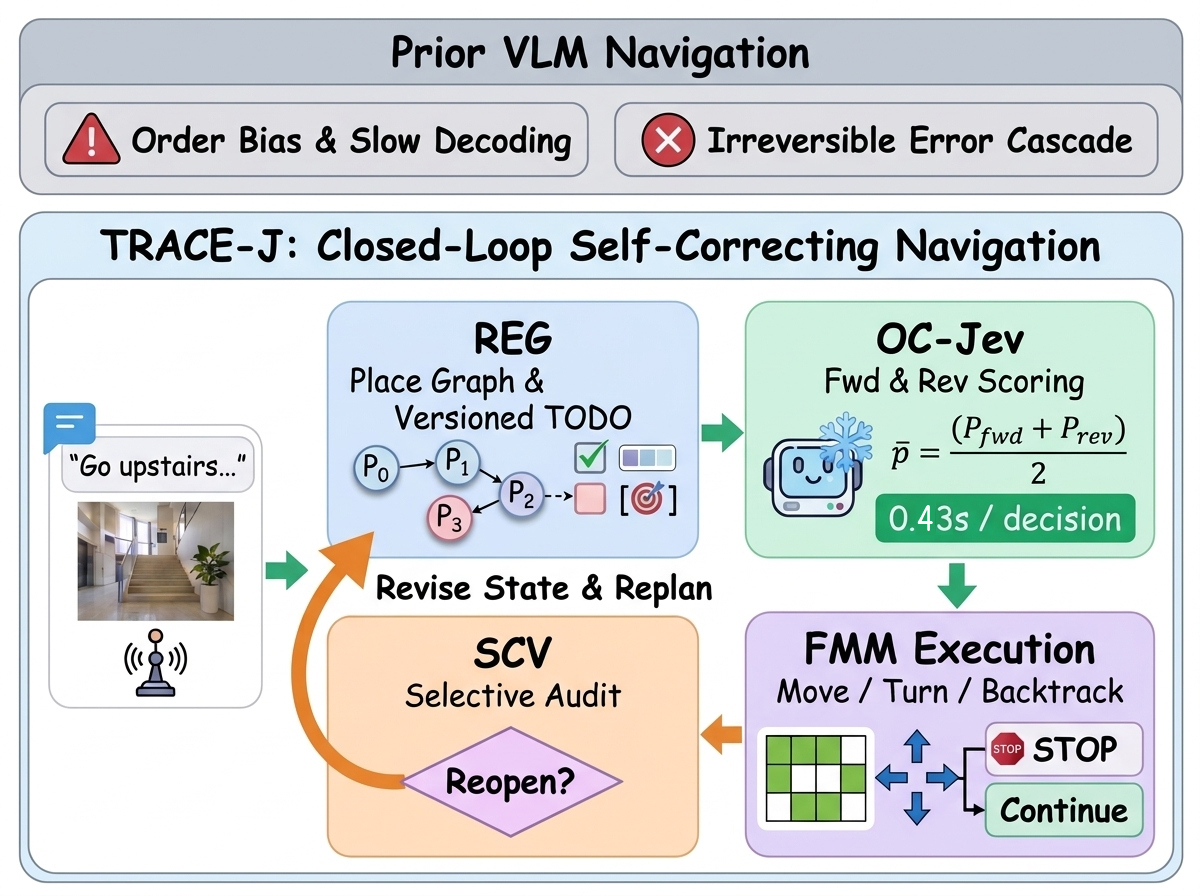}
\caption{\textbf{Comparison with prior VLM navigation and TRACE-J overview.} Unlike prior pipelines with order bias, slow decoding, and irreversible state errors, TRACE-J closes the loop via REG, order-calibrated first-token readout, FMM execution, and selective audits (SCV).}
\label{fig:teaser}
\vspace{-10pt}
\end{figure}

Vision-and-language navigation (VLN) requires an agent to follow language instructions in unknown environments using partial visual observations~\cite{krantz2020vlnce,ku2020rxr,an2024etpnav,cheng2025navila}. Recent VLM-based VLN approaches typically annotate candidate waypoints on observed images and provide these annotated images together with language instructions to VLMs for waypoint selection~\cite{chen2025aoplanner,pan2026o2cnav,qiao2025opennav}. However, this VLM-based sequential decision-making process faces three coupled challenges:

\textbf{(1) Unreliable and costly readout.} VLM-based candidate selection is sensitive to the ordering of options in prompts~\cite{pezeshkpour2024order,wang2024fair}. Our five-option experiments show that VLMs do not select candidate options uniformly; instead, selection rates range from 16.58\% to 24.60\% for Qwen-VL-27B and swing from 7.92\% at the first position to 29.89\% at the last position for InternVL3-8B (Fig.~\ref{fig:option_position_bias}). Consequently, the same candidate set may lead to different action selections under different prompt orders. Moreover, traditional JSON-based action generation may produce invalid outputs outside the predefined action space, while autoregressive reasoning requires token-by-token generation, resulting in substantial inference latency.

\textbf{(2) Persistent state errors.} Beyond per-step action readout, sequential navigation relies on accurate sub-instruction progress judgments, where mistaken decisions can corrupt task memory. Once accepted into memory, such errors propagate to dependent sub-instructions and increasingly misguide subsequent navigation. Recovering from these errors requires reconsidering not only the original completion judgment but also the subsequent task states that depend on it.

\textbf{(3) Costly verification.} Recovering from such cascading state errors requires re-examining previous decisions. Re-examining all subtasks at every step incurs substantial model overhead. Thus, selectively identifying suspect subtask states for re-examination and reliably confirming contradictions before revising them remain challenging.

Our key insight is to treat subtask completion as an evidence-backed, revisable claim: correcting a mistaken judgment should also revise the downstream progress that depends on it. To address these challenges, we propose \textbf{TRACE-J}, a framework for \underline{T}ask-state \underline{R}evision with \underline{A}ction-\underline{C}onditioned \underline{E}xperience (Fig.~\ref{fig:teaser}). To mitigate \emph{unreliable and costly readout}, \textbf{Order-Calibrated Jev-like Decisions (OC-Jev)} scores action alternatives using their first-token probabilities and averages the probabilities of each candidate across the forward (original) order $\pi$ and its reverse order $R\pi$. To resolve \emph{persistent state errors}, the \textbf{Revisable Experience Graph (REG)} links subtask states to their supporting evidence, predecessor dependencies, and visited locations, enabling the agent to revise both mistaken judgments and their dependent downstream task states while retaining traversed routes for backtracking and experience reuse. To avoid \emph{costly verification}, \textbf{Selective Completion Verification (SCV)} schedules targeted audits on selected subtask states and updates REG only when contradictions are confirmed. OC-Jev then uses the information stored in REG to decide whether to continue navigating or backtrack, and where to return.

\paragraph{Contributions.}
\textbf{(1) Order-calibrated (OC) first-token decision mechanism for VLM navigation.}
With two forward passes, OC-Jev uses the first-token logits to evaluate every candidate pair in both relative orders while keeping visual evidence fixed. It aligns and averages candidate scores for action selection, and reuses the disagreement between the two passes to trigger verification without additional model calls.
\textbf{(2) A self-correcting navigation framework with revisable and auditable experience.}
Beyond append-only memories and retrospective trajectory checks~\cite{zheng2026threestepnav}, coupling REG with SCV binds completion claims to immutable checkpoint evidence, versioned prefix dependencies, and spatial place memory, unifying selective auditing, task-state revision, physical backtracking, and semantic experience reuse in a closed loop.
\textbf{(3) State-of-the-art performance and efficiency.}
Using a single frozen 27B VLM, TRACE-J achieves the best or second-best results across all navigation metrics on both R2R-CE and RxR-CE, outperforming baselines built on much larger models such as GPT-5 and Qwen3-VL-235B while achieving mean waypoint decision times of 0.433\,s and 0.446\,s on A100 GPUs.
\begin{figure*}[t]
\centering
\includegraphics[width=\textwidth]{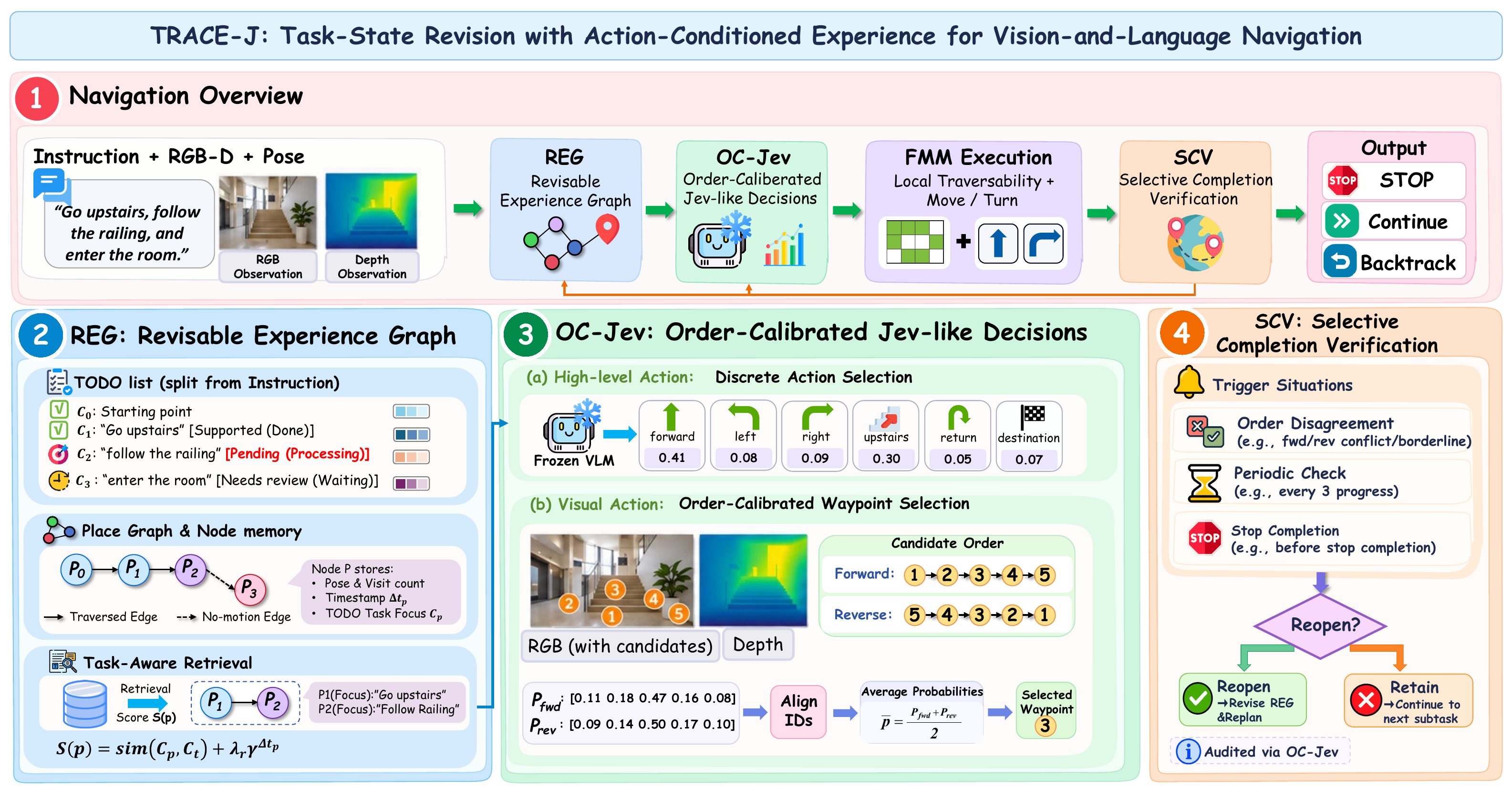}
\caption{\textbf{TRACE-J navigation framework.} REG supplies the active TODO clause and retrieved history to OC-Jev, which scores forward and reverse candidate orders to select actions, waypoints, progress, and STOP; an \texttt{advance} appends a \texttt{supported} version to REG. Order disagreement, low-margin advances, periodic checks, and final-clause completion schedule SCV audits of saved REG checkpoints. Only confirmed contradictions are written back, reopening the clause and marking its descendants \texttt{needs\_review}; OC-Jev then continues or backtracks to a remembered waypoint, executed by FMM.}
\label{fig:framework}
\end{figure*}

\section{Related Work}
\label{sec:related_work}

\paragraph{Visual waypoint selection methods.}
Foundational VLN agents in continuous environments either train end-to-end policies~\cite{an2024etpnav,cheng2025navila,wei2026streamvln,zeng2026janusvln,wei2026dualvln,hong2026simplevln} or prompt foundation models in a zero-shot manner~\cite{qiao2025opennav,shi2025smartway,ding2026lavira,wang2026dreamnav}. Visual waypoint selection methods identify traversable waypoints from visual observations, project the candidate waypoints onto the view images, and provide the annotated view images together with task instructions to VLMs for waypoint selection. AO-Planner~\cite{chen2025aoplanner} uses ground segmentation to identify traversable regions, generate candidate waypoints and paths, and guide high-level path selection. O2C-Nav~\cite{pan2026o2cnav} projects sparse, history-aware candidate waypoints onto RGB images as visual markers, enabling a VLM to select navigation targets with a single call per step, while ReliableNav~\cite{shi2026reliablenav} incorporates uncertainty-aware evaluation into zero-shot waypoint selection.

\paragraph{Graph-memory navigation methods.}
These methods leverage waypoint graphs to organize spatial relationships, environmental connectivity, and navigation experiences, supporting spatial reasoning and history-aware navigation decisions~\cite{li2026hsgm,nguyen2026openbelief}. HSGM~\cite{li2026hsgm} builds a hierarchical semantic-geometric map to bridge 2D observations and 3D spatial context. GC-VLN~\cite{yin2025gcvln} converts instructions into graph constraints and determines waypoints through constraint solving, using a navigation tree and backtracking to handle ambiguous solutions. OMAP-VLN~\cite{li2026omapvln} maintains a dynamically updated topological graph with visitation records and exposes this information through history-aware prompts. SpaceVLN~\cite{deng2026spacevln} constructs a spatial waypoint graph and subtask-grounded landmark memory to support task-guided spatial reasoning. Most existing methods focus on constructing and reusing graph-based memories, implicitly treating stored information as reliable without explicitly verifying or revising potentially incorrect records.

\paragraph{Sub-instruction navigation methods.}
These methods divide the full instruction into sub-instructions and use VLMs to assess their completion status, determining when to proceed to the next sub-instruction~\cite{guo2026awarevln,wang2026vernav,wang2026seekvln,shi2026navharness}. CA-Nav~\cite{chen2025canav} formulates navigation as sequential sub-instruction completion, using explicit constraints to determine when to advance. STRIDER~\cite{he2025strider} compares observations before and after execution to assess progress and generate feedback for subsequent decisions. Three-Step Nav~\cite{zheng2026threestepnav} combines global planning and local grounding with retrospective verification of completed sub-instructions against the executed trajectory. However, these methods primarily use sub-instruction completion to guide navigation progress, without explicitly connecting completion states to graph-based spatial memory and task dependencies.

\section{Method}
\label{sec:method}
\subsection{Framework Overview}
Figure~\ref{fig:framework} illustrates the overall TRACE-J navigation framework. Given a navigation instruction and online RGB-D observations, the agent maintains a Revisable Experience Graph (REG, Sec.~\ref{sec:reg}) that connects visited places and observed transitions with node memory. The instruction is organized into ordered TODO clauses, while REG retrieves task-relevant historical experiences to construct the decision context. Based on the instruction, current observations, active subtask progress, and retrieved experiences, Order-Calibrated Jev-like Decisions (OC-Jev, Sec.~\ref{sec:ocjev}) evaluates executable alternatives by aligning and averaging first-token candidate probabilities across forward and reverse option orders. Selected actions are then executed through  Fast Marching Method (FMM) controller. Meanwhile, Selective Completion Verification (SCV, Sec.~\ref{sec:scv}) audits selected historical subtask-state versions against their saved evidence and necessary conditions. Confirmed contradictions trigger dependency-aware updates in REG, allowing OC-Jev to select subsequent actions using the revised task states and remembered return locations.

\subsection{Revisable Experience Graph (REG)}
\label{sec:reg}
At each navigation step, spatial observations and task progress are organized by REG, which couples a place graph with versioned subtask states. The place graph records visited locations and directed observed transitions, while the versioned subtask states record what the agent currently believes it has completed, the evidence for that judgment, and its dependencies on earlier judgments. Through this unified representation, REG serves three roles: \emph{verification}, by preserving past observations and movements for checking previous judgments; \emph{correction}, by updating confirmed incorrect completion states, marking dependent tasks for reassessment, and providing previously visited locations for backtracking; and \emph{experience reuse}, by retaining traversed routes to enable efficient navigation to previously visited destinations once the environment has been mapped.

\paragraph{Linking places, evidence, and subtask states.}
Place nodes retain measured position, visit count, observation timestamp, and a brief task-focus description, while directed edges record observed transitions (grid discretization, node merging, and no-motion logging details are in Supplementary Sec.~B.2). To construct a bounded history for the active TODO clause $c_t$ in TODO list, REG retrieval scores each visited place $p$ by combining a semantic similarity $\operatorname{sim}(C_p,C_t)$ with a temporal recency term:
\begin{equation}
  S(p)=\operatorname{sim}(C_p,C_t)+\lambda_r\gamma^{\Delta t_p},\; \gamma\in(0,1)
\label{eq:retrieval}
\end{equation}
where $C_p$ and $C_t$ denote the text embeddings of the task-focus description stored at place $p$ and of the active TODO clause $c_t$, and $\operatorname{sim}(C_p,C_t)$ is their cosine similarity min-max normalized to $[0,1]$ over all visited places; $\Delta t_p$ is the number of memory updates since place $p$ was last observed, $\gamma$ is the recency decay factor, and $\lambda_r$ is the recency weight. The top three highest-scoring places and their traversed neighbors are retrieved. Each supported subtask-state version points to its saved completion checkpoint: the images and view labels presented to the model, waypoint history, and observed execution. This packet connects the task judgment to the visited experience on which it was based. Model proposals are distinguished from executed motion, allowing later interpretations to be revised without overwriting historical observations.

\paragraph{Versioned subtask states and experience reuse.}
The instruction is split into $N$ ordered literal TODO clauses. For clause $i\in\{1,\dots,N\}$, REG stores its subtask-state versions as successive append-only records $v\ge 0$:
\begin{equation}
h_i^{(v)}=(s_i^{(v)},\mathcal B_i^{(v)},d_i^{(v)},\mathcal D_i^{(v)}),
\label{eq:subtask_state}
\end{equation}
where $s_i^{(v)}\in\{\texttt{pending},\texttt{supported},\texttt{needs\_review}\}$ is the completion status, $\mathcal B_i^{(v)}$ references its saved evidence packet, $d_i^{(v)}$ identifies the recorded decision, and $\mathcal D_i^{(v)}=\{h_j^{(v_j)}\mid j<i,\,s_j^{(v_j)}=\texttt{supported}\}$ records sequential prefix dependencies. Indexing $\mathcal D_i^{(v)}$ by version IDs $h_j^{(v_j)}$ rather than a flat status list tracks which checkpoint $\mathcal B_j^{(v_j)}$ downstream judgments relied upon, preserves visited places for backtracking, and scopes audit caps and location-suppression caches to individual versions. All clauses start at $v=0$ as \texttt{pending}; only \texttt{supported} clauses are exposed as completed, whereas \texttt{pending} and \texttt{needs\_review} are exposed as incomplete with the earliest incomplete clause as the active TODO clause $c_t$. Beyond online revision, retained experience enables semantic route reuse: for a new instruction in a mapped scene, the VLM selects a reusable endpoint in REG in one call, and the agent follows stored directed edges with zero VLM calls (Sec.~\ref{sec:experience_reuse}; Supplementary Sec.~B).

\subsection{Order-Calibrated Jev-like Decisions (OC-Jev)}
\label{sec:ocjev}
\begin{figure}[!t]
\centering
\includegraphics[width=0.92\columnwidth]{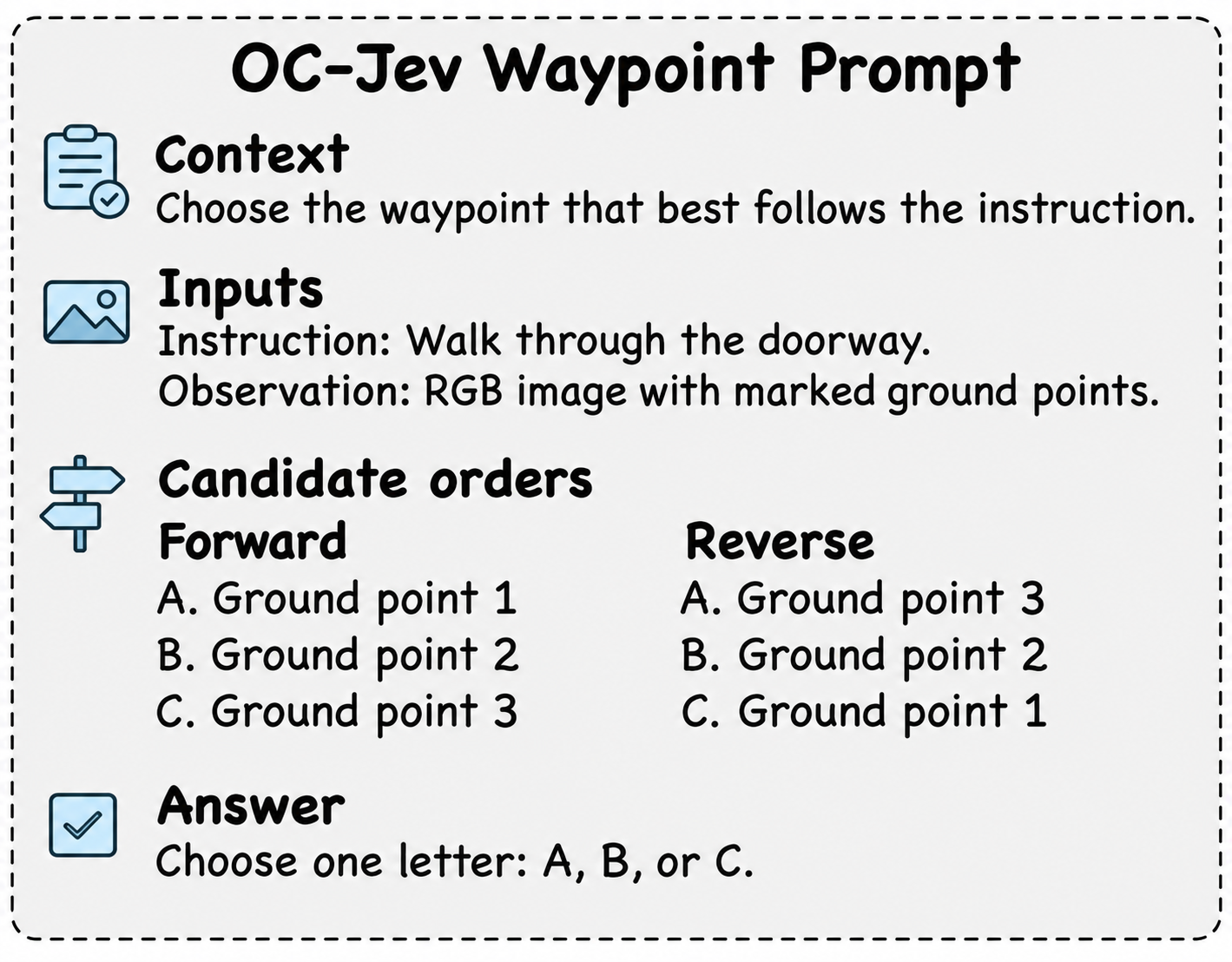}
\caption{\textbf{Example OC-Jev waypoint prompt.} The marked RGB image and instruction stay fixed across the two prompts. Ground point 1 is labeled A in the forward order and C in the reverse order. OC-Jev reads the first-token scores, maps each letter back to its ground-point ID, and averages the probabilities for each point.}
\label{fig:ocjev_prompt}
\end{figure}
Given the active TODO clause and historical experiences retrieved from REG, the agent must reliably and rapidly evaluate discrete decisions across four stages: (i) selecting high-level actions (movement directions, stair traversal, destination proposals, or backtracking to a remembered REG waypoint), (ii) grounding the chosen movement into depth-supported visual waypoints on RGB views (Fig.~\ref{fig:ocjev_prompt}), (iii) judging subtask progress (\texttt{keep} vs.\ \texttt{advance}, triggered after at least $0.50\,\mathrm{m}$ of displacement from the preceding check), and (iv) confirming arrival (STOP). Recent decision-only models such as Jev~\cite{typesafe2026jev} replace decoding with first-token scoring, but are closed-source, text-only, and single-order; on our frozen 27B VLM, Jev-style first-token readout suffers position bias and drops SR by 13.0 points (Table~\ref{tab:component_ablation}). To enable fast and order-robust visual navigation with open-weight VLMs, we propose \textbf{OC-Jev}, which pairs finite-choice first-token readout with an \textbf{Order-Calibrated (OC)} mechanism. Each decision supplies context $C$ and a candidate set $\mathcal A=\{a_1,\dots,a_m\}$ ($m\le 26$) with stable semantic IDs. Under prompt ordering (presentation) $\pi$, candidate $a\in\mathcal A$ is assigned to a single-token answer letter $\ell_\pi(a)\in\{\texttt{A},\texttt{B},\dots\}$. The frozen model's first-token logits $z_\pi$ define
\begin{equation}
p_\pi(a\mid C)=\frac{\exp z_\pi[\ell_\pi(a)]}{\sum_{b\in\mathcal A}\exp z_\pi[\ell_\pi(b)]}.
\label{eq:finite}
\end{equation}
Normalization is restricted to the supplied answer letters, returning relative candidate support without decoding reasoning or answer tokens. \textbf{Order-Calibrated (OC) bidirectional readout:} unlike single-order Jev, pairwise judge swapping~\cite{wang2024fair}, or $m!$-permutation ensembling, OC keeps visual markers and textual evidence in $C$ fixed while reassigning answer letters to stable candidate IDs across $\pi$ and its full reversal $R\pi$ ($\operatorname{pos}_{R\pi}(a)=m+1-\operatorname{pos}_\pi(a)$; Fig.~\ref{fig:ocjev_prompt}), mapping probabilities back to semantic IDs before averaging:
\begin{equation}
\begin{gathered}
\bar p(a)=\tfrac12\big[p_\pi(a\mid C)+p_{R\pi}(a\mid C)\big]\\
a^*=\arg\max_{a\in\mathcal A}\bar p(a).
\end{gathered}
\label{eq:order}
\end{equation}
Full reversal uniquely inverts every candidate pair's relative order ($d_K(\pi,R\pi)=1$) in two forward passes, while top-choice disagreement between the two orders or a small top-two margin in the averaged candidate probabilities serves as a zero-cost uncertainty signal to trigger SCV (Sec.~\ref{sec:scv}; validated in Sec.~\ref{sec:order_study}). We use the same forward--reverse readout (Eq.~\eqref{eq:order}) for high-level actions, visual waypoint grounding, ordinary progress checks (where choosing \texttt{advance} appends a \texttt{supported} version in REG), and STOP checks. Action ties use deterministic ID order; progress ties retain the incomplete state.

\subsection{Selective Completion Verification (SCV)}
\label{sec:scv}
While OC-Jev calibrates per-step decisions, an ordinary progress check may still prematurely mark a subtask as \texttt{supported} in REG. To detect and correct such errors without re-evaluating every subtask at every step, SCV selectively revisits supported subtask-state versions stored in REG. Whereas ordinary progress judgment asks whether a clause as a whole is complete, SCV checks whether its saved evidence contradicts a necessary condition of that completion. This focused test can expose an inconsistency in an earlier judgment without treating a later observation as evidence of the earlier physical state.

\paragraph{Targeted historical auditing.}
SCV decomposes the audited clause into at most three necessary conditions (contiguous literal spans of the clause), preserving conditional or alternative scopes that cannot safely be separated. It retains the original checkpoint images, labels, and observed execution, but removes the previous completion conclusion and model advice. Audits are triggered in three ways. \emph{(i) Order-unstable decisions:} an advance whose top-ranked choices under $\pi$ and $R\pi$ disagree or whose top-two margin of the averaged candidate probabilities is $\le 0.10$ is audited immediately, and a high-level action whose two top-ranked choices disagree sets an audit flag for the oldest unaudited supported version. \emph{(ii) Periodic checks:} every three eligible progress checks, the oldest unaudited supported version is audited. Queued and periodic audits execute once the checkpoint is at least two navigation observations old. \emph{(iii) Final-clause completion:} a newly supported final clause is audited immediately, before the STOP check. Each supported version is audited at most once. Exact scheduling rules are in Supplementary Sec.~B.

\paragraph{Consistency-gated retraction.}
Each extracted condition is judged over $\mathcal A_{\mathrm{rev}}=\{\mathrm{MET},\mathrm{UNMET},\mathrm{UNKNOWN}\}$ using three cyclic presentations $\pi_0,\pi_1,\pi_2$ so that each semantic alternative occupies every answer position once:
\begin{equation}
q(a)=\tfrac13\sum_{k=0}^{2}p_{\pi_k}(a\mid C),\; a\in\mathcal A_{\mathrm{rev}}.
\label{eq:review}
\end{equation}
A tied maximum returns UNKNOWN. UNMET passes the consistency gate only if it is the unique top-ranked choice in every presentation $\pi_k$ and satisfies the support-mass threshold:
\begin{equation}
q(\mathrm{UNMET})\geq0.60,
\label{eq:gate}
\end{equation}
which under normalized scores also guarantees a margin of at least $0.20$ over every other option. The first condition passing this gate receives a focused binary $\{\texttt{reopen},\texttt{retain}\}$ confirmation check on the same checkpoint using the two-order readout in Eq.~\eqref{eq:order}. Retraction requires \texttt{reopen} to win under both orders with $\bar p(\texttt{reopen})\ge 0.60$. The audit terminates immediately after this binary confirmation (whether accepted or rejected), or after testing all extracted conditions; it therefore requires at most $3\times 3+2=11$ first-token scoring passes. Unconfirmed or ambiguous checks preserve the current subtask state.We further conduct a sensitivity study on this $0.60$ threshold in Supplementary Sec.~C.1, confirming that performance remains robust around this choice.

\paragraph{Dependency-aware state revision and recovery.}
When SCV confirms a contradiction, REG appends a \texttt{pending} version for the challenged clause and follows $\mathcal D_i^{(v)}$ transitively to append \texttt{needs\_review} versions for its dependent descendants. Retaining versioned history rather than resetting a flat list preserves traversed place nodes and checkpoints as backtracking targets, clears stale location-suppression caches only for invalidated versions, and keeps future versions $h_i^{(v+1)}$ auditable under the at-most-once cap. State revisions are applied before the next action; to regain \texttt{supported} status in REG, the reopened clause and its invalidated descendants must subsequently obtain new accepted completion judgments in instruction order, while OC-Jev selects the next action using the revised task states.

\subsection{Execution and Stopping Policy}
\label{sec:termination}
After a destination proposal, the controller approaches the grounded waypoint, acquires views, and makes a whole-instruction STOP decision. Any due final-clause audit runs first, but incomplete TODO clauses do not independently veto STOP: arrival is judged from the whole instruction and current evidence. The controller issues a fallback STOP after the third accumulated arrival rejection. Model-accepted STOP, fallback STOP, and action-budget exhaustion are recorded separately; a proposed STOP is not counted as executed if the budget expires during observation acquisition.

\begin{table*}[t]
\centering
\caption{\textbf{Zero-shot navigation performance on R2R-CE and RxR-CE.} For each metric, the best results are highlighted in \colorbox[HTML]{DADADA}{\textbf{bold}}, while the second-best in \underline{underline}. Waypoint decision time $t_{\mathrm{dec}}$ is in seconds.}
\label{tab:main_results}
\small
\setlength{\tabcolsep}{3.5pt}
\renewcommand{\arraystretch}{1.08}
\newcommand{\mainTableMethodWidth}{155pt}
\newcommand{\joinBackboneDivider}{%
  \noalign{%
    \nointerlineskip
    \hbox to 0pt{%
      \hskip\dimexpr\mainTableMethodWidth+2\tabcolsep\relax
      \smash{\vrule width\arrayrulewidth
        height\dimexpr\aboverulesep+\cmidrulewidth+\belowrulesep\relax}%
      \hss
    }%
    \nointerlineskip
  }%
}
\resizebox{\textwidth}{!}{%
\begin{tabular}{l|l|cccccccccc}
\specialrule{1.5pt}{1.5pt}{1.5pt}
\multirow{2}{*}{\makebox[\mainTableMethodWidth][l]{\textbf{Method [venue/year]}}} & \multirow{2}{*}{\makebox[134pt][l]{\textbf{Backbone}}} & \multicolumn{5}{c}{\textbf{R2R-CE}} & \multicolumn{5}{c}{\textbf{RxR-CE}} \\
\cmidrule(lr){3-7}\cmidrule(lr){8-12}
\joinBackboneDivider
 & & \makebox[26pt]{NE$\downarrow$} & \makebox[26pt]{OSR$\uparrow$} & \makebox[26pt]{SR$\uparrow$} & \makebox[26pt]{SPL$\uparrow$} & \makebox[26pt]{$t_{\mathrm{dec}}\downarrow$} & \makebox[26pt]{NE$\downarrow$} & \makebox[26pt]{SR$\uparrow$} & \makebox[26pt]{SPL$\uparrow$} & \makebox[26pt]{nDTW$\uparrow$} & \makebox[26pt]{$t_{\mathrm{dec}}\downarrow$} \\
\midrule
HSGM~\cite{li2026hsgm} [CVPR'26] & GPT-5 & 5.42 & 58.7 & 47.9 & \underline{32.8} & 20.731 & 7.43 & 41.8 & 25.1 & \underline{54.9} & 13.492 \\
AO-Planner~\cite{chen2025aoplanner} [AAAI'25] & \shortstack[l]{GPT-4o + Gemini-1.5-Pro} & 6.95 & 38.3 & 25.5 & 16.6 & 21.265 & 10.75 & 22.4 & 15.1 & 33.1 & 13.141 \\
CA-Nav~\cite{chen2025canav} [TPAMI'25]$^\dagger$ & GPT-4 + BLIP-2 & 7.58 & 48.0 & 25.3 & 10.8 & 10.388 & 10.37 & 19.0 & 6.0 & 13.5 & 8.814 \\
GC-VLN~\cite{yin2025gcvln} [CoRL'25] & \shortstack[l]{DeepSeek-R1 + Grounded-SAM-2} & 7.30 & 41.8 & 33.6 & 16.3 & 9.882 & 8.80 & 33.8 & 13.8 & 31.7 & 9.894 \\
STRIDER~\cite{he2025strider} [NeurIPS'25]$^\dagger$ & \shortstack[l]{GPT-4o + Qwen-VL-Max} & 6.91 & 39.0 & 35.0 & 30.3 & 17.755 & 11.19 & 21.2 & 9.6 & 30.1 & 18.364 \\
OMAP-VLN~\cite{li2026omapvln} [ICRA'26]$^\dagger$ & GPT-5-mini & 6.12 & 55.0 & 41.0 & 25.4 & -- & 7.56 & 35.7 & 21.7 & 42.4 & -- \\
Three-Step Nav~\cite{zheng2026threestepnav} [AISTATS'26]$^\dagger$ & GPT-5 & 5.87 & 39.0 & 34.0 & 29.1 & \underline{7.125} & 9.21 & 22.0 & 16.1 & 45.7 & \underline{6.613}\\
ReliableNav~\cite{shi2026reliablenav} [TMM'26] & GPT-4o & 5.12 & 48.9 & 33.8 & 29.8 & 32.471 & 8.86 & 25.7 & 19.0 & 43.1 & 27.450 \\
SpaceVLN~\cite{deng2026spacevln} [arXiv'26] & \shortstack[l]{Qwen3.5-122B-A10B + Qwen3.5-35B-A3B} & \underline{5.00} & 62.4 & 48.9 & 32.0 & -- & \underline{6.10} & \cellcolor[HTML]{DADADA}\textbf{46.6} & \cellcolor[HTML]{DADADA}\textbf{30.1} & -- & -- \\
O2C-Nav~\cite{pan2026o2cnav} [arXiv'26]$^\dagger$ & \shortstack[l]{Gemini-2.5-Pro (R2R) + Qwen3-VL-235B (RxR)} & 5.75 & \underline{65.0} & \underline{49.3} & 30.9 & 14.002 & 8.65 & 28.4 & 18.7 & 41.5 & 20.068 \\
\midrule
\textbf{TRACE-J (ours)} & Qwen-VL-27B & \cellcolor[HTML]{DADADA}\textbf{4.74} & \cellcolor[HTML]{DADADA}\textbf{71.3} & \cellcolor[HTML]{DADADA}\textbf{54.2} & \cellcolor[HTML]{DADADA}\textbf{36.41} & \cellcolor[HTML]{DADADA}\textbf{0.433} & \cellcolor[HTML]{DADADA}\textbf{5.43} & \underline{44.79} & \underline{29.77} & \cellcolor[HTML]{DADADA}\textbf{56.60} & \cellcolor[HTML]{DADADA}\textbf{0.446} \\
\specialrule{1.3pt}{2pt}{1pt}
\end{tabular}}
\par\smallskip
\begin{minipage}{\textwidth}\footnotesize
TRACE-J runs on the full R2R-CE and English RxR-CE val-unseen splits (mean over episodes); baselines cite reported scopes ($^\dagger$100-episode R2R-CE subset; Detailed setting in Supplementary Secs.~A, D).
\end{minipage}
\end{table*}

\setlength{\textfloatsep}{8pt plus 2pt minus 2pt}
\setlength{\dbltextfloatsep}{8pt plus 2pt minus 2pt}
\section{Experiments}
\label{sec:experiments}

\subsection{Experimental Setup}
We evaluate TRACE-J on R2R-CE~\cite{krantz2020vlnce} and RxR-CE~\cite{ku2020rxr}; dataset subsets, controller settings, metrics, and timing protocols are in Supplementary Sec.~A.

\subsection{Overall Performance}
Table~\ref{tab:main_results} summarizes zero-shot performance on R2R-CE and RxR-CE (TRACE-J is evaluated across the full R2R-CE and English RxR-CE \texttt{val-unseen} splits, averaging episode-level metrics uniformly; baseline scores follow their original reported scopes, and $t_{\mathrm{dec}}$ uses a unified protocol; Supplementary Secs.~A, D). On full R2R-CE, TRACE-J achieves the best results across all metrics with 54.2\% SR, 71.3\% OSR, 36.41 SPL, and 4.74\,m NE, surpassing the strongest full-split baselines SpaceVLN (48.9\% SR, 32.0 SPL) by 5.3 SR / 4.41 SPL points and HSGM (47.9\% SR, 32.8 SPL) by 6.3 SR / 3.61 SPL points, and standing 4.9 SR / 5.51 SPL points above the 100-episode baseline O2C-Nav (49.3\% SR, 30.9 SPL). On full RxR-CE, TRACE-J attains the best NE (5.43\,m) and nDTW (56.60), ranking second in SR (44.79\%) and SPL (29.77\%) behind SpaceVLN (122B + 35B). With a single frozen 27B VLM, TRACE-J outperforms much larger models (GPT-5, Gemini-2.5-Pro, Qwen3-VL-235B) with mean waypoint decision times of 0.433\,s on R2R-CE and 0.446\,s on RxR-CE. Controlled order studies (Sec.~\ref{sec:order_study}) and 100-episode ablations (Table~\ref{tab:component_ablation}) confirm that OC-Jev provides the largest gain, complemented by REG and SCV (Sec.~\ref{sec:ablation}).

\subsection{Controlled Candidate-Order Analysis}
\label{sec:order_study}
\begin{figure}[!t]
\centering
\includegraphics[width=\columnwidth]{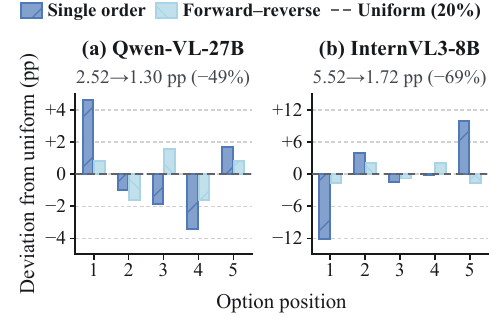}
\caption{\textbf{Option-position preferences under single-order and forward--reverse scoring.} Bars show deviations from 20\% for (a) Qwen-VL-27B and (b) InternVL3-8B. Panels use different vertical scales.}
\label{fig:option_position_bias}
\vspace{-8pt}
\end{figure}

\paragraph{Position preferences.}
To test whether VLMs exhibit position bias, we evaluate five-candidate selections across full permutations of the five options. Since every option occupies each of the five positions equally often, an order-invariant VLM should select each position in 20\% of decisions. However, single-order scoring deviates markedly from this 20\% uniform reference (Fig.~\ref{fig:option_position_bias}, dark bars): Qwen-VL-27B selects the first position in 24.60\% of decisions (and the fourth in 16.58\%), while InternVL3-8B selects the first and last in 7.92\% and 29.89\%, confirming strong position preferences. These biases are not mitigated by simply increasing the number of candidates, as shown in Supplementary Sec.~A.3.

\begin{figure}[!t]
\centering
\includegraphics[width=\columnwidth]{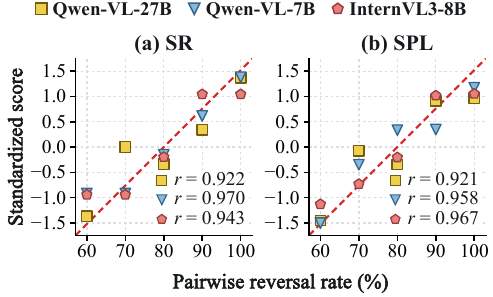}
\caption{\textbf{Pairwise reversal and navigation performance.} (a) SR and (b) SPL, standardized within each backbone and metric across the five reversal rates ($100d_K$ percent). Legends report Pearson $r$ across the five reversal rates.}
\label{fig:reversal_sr_spl}
\end{figure}

\begin{figure*}[!t]
\centering
\includegraphics[width=\textwidth]{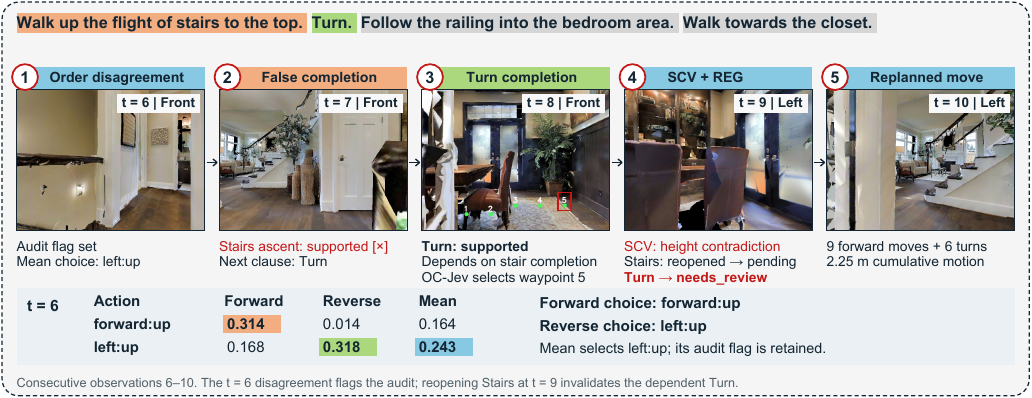}
\caption{\textbf{Case of order disagreement, task-state revision, and replanning.} At $t=6$, the forward and reverse candidate orders rank \texttt{forward:up} and \texttt{left:up} highest, with averaged probabilities of 0.164 and 0.243, setting a deferred audit flag. At $t=7$, the agent prematurely marks ``stair ascent'' as \texttt{supported}, and at $t=8$ it marks the dependent ``Turn'' clause as \texttt{supported}. Once the two-observation audit gap is satisfied at $t=9$, SCV audits the saved $t=7$ checkpoint, reopens ``stair ascent'' (\texttt{pending}), and invalidates the dependent ``Turn'' clause (\texttt{needs\_review}); OC-Jev then replans toward historical waypoint~0 in REG.}
\label{fig:reg_scv_case}
\end{figure*}
\paragraph{Two-pass aggregation.}
Aggregating one forward and one reverse pass—aligning outputs by candidate ID and averaging their first-token probabilities—mitigates this bias (Fig.~\ref{fig:option_position_bias}, light bars), cutting the mean absolute deviation from 20\% from 2.52 to 1.30 percentage points for Qwen-VL-27B (49\%) and from 5.52 to 1.72 for InternVL3-8B (69\%). Supplementing the forward order $\pi$ with a second pass under a different order $\rho$ also improves navigation performance. We categorize the change of $\rho$ relative to $\pi$ into positional shift (translation) and relative-order inversion (reversal), measured by Spearman's footrule $F$ and the pairwise reversal rate $d_K$ (normalized Kendall distance):
\begin{equation}
\begin{gathered}
F = \textstyle\sum_i
|\operatorname{pos}_{\pi}(i)-\operatorname{pos}_{\rho}(i)|,\\
d_K(\pi,\rho) = I(\pi,\rho)/\tbinom{m}{2}.
\end{gathered}
\label{eq:kendall}
\end{equation}
where $m$ is the candidate count and $I(\pi,\rho)$ counts inverted candidate pairs. For $m=5$, a cyclic shift $(3,4,5,1,2)$ and full reversal $(5,4,3,2,1)$ both have maximum shift $F=12$ relative to $(1,2,3,4,5)$, with $d_K=0.60$ and $1.00$.

\paragraph{Pairwise reversal and navigation performance.}
Under the same maximum footrule distance ($F=12$), we compare second-pass orders with $d_K\in\{0.60,0.70,0.80,0.90,1.00\}$ on the fixed 100-episode R2R-CE subset (exact second-pass permutation schedules are given in Supplementary Sec.~A.1). Figure~\ref{fig:reversal_sr_spl} shows that at identical $F$, navigation performance correlates positively with the pairwise reversal rate across all three VLMs (Pearson $r\in[0.922,0.970]$ for SR and $[0.921,0.967]$ for SPL). Among second-pass permutations, full reversal uniquely achieves the maximum pairwise reversal rate ($d_K=1.00$) and empirically attains or ties the highest SR and SPL across all three tested backbones (54.0\% SR with Qwen-VL-27B on this subset).

\subsection{Ablation Study}
\label{sec:ablation}

\begin{table}[t]
\centering
\caption{\textbf{TRACE-J ablations on R2R-CE.} Each variant changes one component of the full TRACE-J model and uses the same 100 R2R-CE evaluation episodes with the frozen 27B VLM.}
\label{tab:component_ablation}
\small
\setlength{\tabcolsep}{4pt}
\begin{tabular}{@{}lrrrr@{}}
\toprule
Configuration & SR$\uparrow$ & OSR$\uparrow$ & SPL$\uparrow$ & NE$\downarrow$ \\
\midrule
TRACE-J (full) & \textbf{54.0} & \textbf{71.0} & \textbf{37.62} & 4.72 \\
w/o REG retrieval & 52.0 & 70.0 & 37.32 & 4.83 \\
Single-order actor readout & 41.0 & 65.0 & 30.19 & 5.58 \\
w/o clause reopening & 52.0 & 69.0 & 37.09 & 4.85 \\
w/o descendant invalidation & 53.0 & 70.0 & 37.17 & \textbf{4.71} \\
Explanation + JSON & 44.0 & 64.0 & 31.36 & 5.33 \\
\bottomrule
\end{tabular}
\end{table}

Table~\ref{tab:component_ablation} reports ablations on the 100-episode R2R-CE \texttt{val-unseen} subset established in~\cite{qiao2025opennav,shi2025smartway,he2025strider,zheng2026threestepnav,pan2026o2cnav}. Single-order actor readout causes the largest drop ($-13.0$ SR, $-7.43$ SPL), and Explanation + JSON waypoint readout lowers SR by 10.0 points and SPL by 6.26. Disabling REG retrieval (\emph{w/o REG retrieval}) or clause reopening (\emph{w/o clause reopening}) each lowers SR by 2.0 points (SPL by 0.30 and 0.53). Retaining reopening while keeping downstream supported clauses intact (\emph{w/o descendant invalidation}) reaches 53.0\% SR, 70.0\% OSR, 37.17 SPL, and 4.71\,m NE; propagating \texttt{needs\_review} in full TRACE-J yields a net gain of 1 rescued episode with zero regressions ($+1.0$ SR, $+1.0$ OSR, $+0.45$ SPL; e.g., in Episode~472, reopening clause~4 \textit{``walk down a hallway''} invalidates the supported state of clause~5 \textit{``take the first right in the hall''} so the hall-dependent turn is re-evaluated rather than skipped). Detailed ablation scope, audit-scheduling boundaries, and supplementary breakdowns are provided in Supplementary Secs.~A--B.

\begin{figure}[t]
\centering
\includegraphics[width=\columnwidth]{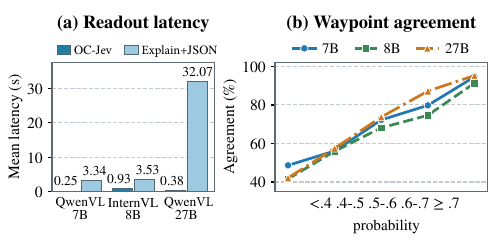}
\vspace{-17pt}
\caption{\textbf{Waypoint readout across VLMs.} (a) Mean two-order latency on R2R-CE. (b) Two-order decision agreement between OC-Jev and Explanation + JSON waypoint readout binned by $\bar p_{\max}$.}
\label{fig:waypoint_readout}
\end{figure}

\paragraph{SCV activity and overhead.}
Across the 100 R2R-CE episodes, selective SCV triggers 167 audits (1.67/ep) and 595 scoring requests (5.95/ep, $<9\%$ of Jev calls). Auditing all 1{,}054 high-level decisions without the at-most-once cap requires $\ge 3{,}162$ requests, and online \emph{All-eligible SCV} under the cap requires 1{,}114 requests for the same \textbf{54.0\%} SR (75.0\% OSR, 38.10 SPL, 4.69\,m NE), cutting verification requests by \textbf{81.2\%} and \textbf{46.6\%}. Among the 167 audits, 38 pass the first-stage gate and trigger binary $\{\texttt{reopen},\texttt{retain}\}$ confirmation (21 completed, 17 incomplete), cutting false retractions among retracted claims from \textbf{55.3\%} (21/38) to \textbf{5.9\%} (1/17) with \textbf{94.1\%} (16/17) confirmation-stage recall on gate-passed false completion claims (excluding unaudited and non-gated checkpoints). Figure~\ref{fig:reg_scv_case} illustrates order disagreement, deferred SCV auditing, clause reopening, descendant invalidation, and replanning.

\paragraph{Waypoint readout.}
On the 100-input R2R-CE readout benchmark (Supplementary Sec.~A.3), mean two-order Explanation + JSON waypoint readout latency is $3.8\text{--}83.8\times$ the mean OC-Jev latency across the three backbones (0.383\,s for 27B). In the two-order agreement experiment on 824 NAVIGATE states from 99 routes, we bin valid multi-candidate pairs by each model's top OC-Jev probability $\bar p_{\max}$. Agreement rises with confidence for all three models, reaching 94.57\% (87/92), 91.30\% (147/161), and 95.24\% (140/147) for Qwen-VL-7B, InternVL3-8B, and Qwen-VL-27B at $\bar p_{\max}\geq0.70$ (Fig.~\ref{fig:waypoint_readout}).

\begin{figure}[!t]
\centering
\includegraphics[width=0.9\columnwidth]{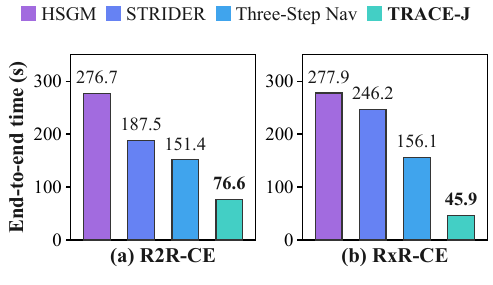}
\vspace{-10pt}
\caption{\textbf{Single-episode end-to-end navigation time.} Cumulative time in seconds for one episode on (a) R2R-CE and (b) RxR-CE. Both panels use the same scale and method order.}
\label{fig:end_to_end_time}
\vspace{-15pt}
\end{figure}

\paragraph{Single-episode end-to-end time.}
Figure~\ref{fig:end_to_end_time} compares cumulative end-to-end time on one episode per dataset against HSGM, STRIDER, and Three-Step Nav (Supplementary Sec.~A.3): TRACE-J finishes in \textbf{76.6\,s} on R2R-CE and \textbf{45.9\,s} on RxR-CE ($2.0\text{--}3.6\times$ and $3.4\text{--}6.1\times$ faster than others).

\begin{figure}[!t]
\centering
\includegraphics[width=\columnwidth]{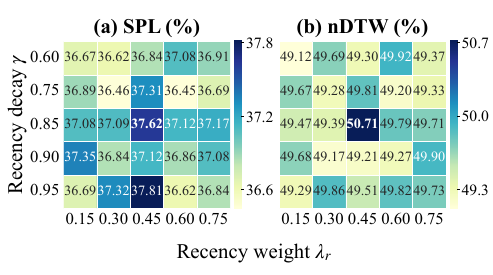}
\vspace{-17pt}
\caption{\textbf{REG-retrieval sensitivity on the 100-episode R2R-CE subset.} The heatmaps show (a) SPL and (b) nDTW across recency settings; the center cell uses the main-table hyperparameters.}
\label{fig:sensitivity}

\end{figure}

\subsection{Experience Graph Reuse}
\label{sec:experience_reuse}
To evaluate REG's semantic reuse beyond exact instruction matching, we generate 5 paraphrases for each of the 53 successful R2R-CE episodes and pair them with same-scene distractors. Given a stored REG and an instruction, Qwen-VL-27B decides in one call whether an instruction satisfies reuse and returns its remembered endpoint; when accepted, the controller follows the stored directed route with zero VLM calls during navigation (Supplementary Sec.~B.4). Single-call reuse judgment reaches \textbf{99.35\%} accuracy (308/310), endpoint selection reaches \textbf{100\%} (264/264) on accepted positives, and zero-call execution succeeds on all 264 accepted trials, yielding \textbf{99.62\%} (264/265) SR while reducing mean primitive actions from 210.92 to 79.36.

\subsection{Sensitivity Analysis}

We vary the recency decay $\gamma$ and weight $\lambda_r$ in REG retrieval across 25 settings on the fixed 100-episode R2R-CE subset (Fig.~\ref{fig:sensitivity}). The main setting gives the best overall trade-off on this subset with the highest nDTW (50.71) and 37.62 SPL, while both metrics remain stable across all 25 settings without finely tuned hyperparameters.

\section{Conclusion}
TRACE-J combines order-calibrated first-token readout (OC-Jev), revisable experience (REG), and selective completion verification (SCV) into a closed loop, reaching 54.2\% SR on full R2R-CE and 44.79\% SR (56.60 nDTW) on full English RxR-CE with a single frozen 27B VLM in sub-second decision time, and 99.62\% (264/265) SR when reusing memorized successful routes with zero execution VLM calls.

\clearpage
\section*{LLM usage statement}
During the preparation of this work, the authors used large language models (LLMs) solely for the purpose of language polishing, grammar correction, and structural refinement of the manuscript text, as well as assisting with minor programming syntax debugging. No LLMs were used for generating core research ideas, designing methodologies, conducting physical experiments, or interpreting empirical results. All scientific insights, experimental data, code implementations, and final conclusions are the exclusive responsibility of the human authors.

{\small
\bibliographystyle{ieeenat_fullname}
\bibliography{main}
}
\end{document}